\documentclass[11pt,letterpaper]{article}
\usepackage[margin=1in,headheight=14pt,headsep=15pt,footskip=29pt]{geometry}
\usepackage[T1]{fontenc}
\usepackage{newtxtext}
\usepackage{amsmath,amsthm}
\usepackage{newtxmath}
\usepackage{graphicx,booktabs,array}
\usepackage{caption,subcaption}
\usepackage{microtype}
\usepackage{cite}
\usepackage{enumitem}
\usepackage{titlesec}
\usepackage{fancyhdr}
\usepackage{placeins}
\usepackage[hidelinks,hyperfootnotes=false]{hyperref}
\hypersetup{
  pdftitle={Robust Bayesian-Informed Predict-Update Neural Filtering for Nonlinear Systems under Imperfect Dynamics},
  pdfauthor={Ji Shi, Songlin Zhou, Xiaopei Jiao, Mingyuan Ma, Di Huang, Stephen S.-T. Yau},
  pdfkeywords={Bayesian state estimation, imperfect dynamics, system identification, prediction-update, physical consistency}
}

\setlist[itemize]{leftmargin=1.6em,itemsep=3pt,parsep=0pt,topsep=5pt}
\renewcommand{\thesection}{\Roman{section}}

\titleformat{\section}{\Large\bfseries}{\thesection.}{0.55em}{}
\titleformat{\subsection}{\large\bfseries}{\Alph{subsection}.}{0.55em}{}
\titleformat{\subsubsection}{\normalsize\bfseries}{\arabic{subsubsection})}{0.45em}{}
\titlespacing*{\section}{0pt}{15pt plus 3pt minus 2pt}{7pt}
\titlespacing*{\subsection}{0pt}{12pt plus 2pt minus 2pt}{5pt}
\titlespacing*{\subsubsection}{0pt}{9pt plus 2pt minus 1pt}{4pt}
\titlespacing*{\paragraph}{0pt}{7pt}{0.6em}
\theoremstyle{remark}
\newtheorem{remark}{Remark}[section]
\title{Robust Bayesian-Informed Predict--Update Neural Filtering\\for Nonlinear Systems under Imperfect Dynamics}
\author{Ji Shi$^{*}$, Songlin Zhou$^{*}$, Xiaopei Jiao, Mingyuan Ma, Di Huang, and Stephen S.-T. Yau}
\date{}
\makeatletter
\renewcommand{\maketitle}{%
  \thispagestyle{plain}
  \begingroup\centering
  {\fontsize{18}{22}\selectfont\bfseries \@title\par}
  \vspace{11pt}
  {\large \@author\par}
  \endgroup
  \vspace{12pt}
}
\makeatother
\newenvironment{summaryblock}
  {\begin{list}{}{\setlength{\leftmargin}{1.4em}\setlength{\rightmargin}{1.4em}%
    \setlength{\topsep}{0pt}}\item[]\small
    {\centering\large\bfseries Abstract\par}\vspace{4pt}\noindent\ignorespaces}
  {\end{list}}
\renewenvironment{abstract}{\ignorespaces}{\par}
\newenvironment{IEEEkeywords}{\par\smallskip\raggedright\noindent\small\textbf{Index Terms}\enspace\ignorespaces}{\par}
\newcommand{\authornote}[1]{\begingroup\renewcommand{\thefootnote}{}\footnotetext{\hspace{-1.8em}\fontsize{8.5}{10.5}\selectfont\raggedright #1}\endgroup}

\begin{document}
\maketitle
\authornote{$^{*}$Ji Shi and Songlin Zhou contributed equally to this work.
Corresponding authors: J. Shi, D. Huang, and S. S.-T. Yau.}%
\authornote{This work was supported in part by the National Natural Science
Foundation of China under Grant Nos. 12101426, 12501613 and 42450242, and in part by the Tsinghua University Education Foundation.}%
\authornote{J. Shi and X. Jiao are with the Academy for Multidisciplinary Studies, Beijing National Center for Applied Mathematics, Capital Normal University, Beijing, 100048, China (e-mail: shiji@cnu.edu.cn, jiaoxiaopei@bimsa.cn).}%
\authornote{S. Zhou is with Qiuzhen College, Tsinghua University, Beijing, 100084, China (e-mail: zhousl24@mails.tsinghua.edu.cn).}%
\authornote{S. S.-T. Yau is with the Department of Mathematical Sciences, Tsinghua University, Beijing, 100084, China (e-mail: yau@uic.edu).}%
\authornote{M. Ma is with the School of Remote Sensing and Information Engineering, Wuhan University, Wuhan, 430079, China \mbox{(e-mail: 2023302131030@whu.edu.cn).}}%
\authornote{D. Huang is with the Hubei Luojia Laboratory, Wuhan University, Wuhan, 430079, China (e-mail: dhuang@whu.edu.cn).}%

\begin{summaryblock}
\begin{abstract}
State estimation for real-world nonlinear systems is challenging when the system dynamics are imperfectly modeled and only limited reference trajectories are available. To address these challenges, we propose a robust prediction--update neural filtering framework (PUNF) grounded in Bayesian estimation theory. By explicitly decomposing the filtering process into prior prediction and posterior update, PUNF assigns each network a clear probabilistic role, thereby improving the interpretability of the filtering architecture. From a maximum a posteriori estimation perspective, we derive a
hybrid loss that combines observation-likelihood and Chapman--Kolmogorov consistency terms with optional reference trajectory supervision. For imperfect dynamics, a dynamics-correction network is introduced to compensate for discrepancies between the mechanistic model and the underlying dynamics. Experiments on three representative nonlinear systems show that PUNF achieves competitive or superior estimation accuracy and generally exhibits more stable performance than the classical and learning-based baselines. Notably, PUNF remains robust to limited reference data and moderate misspecification of the process- and observation-noise covariances, as confirmed by additional ablation and sensitivity studies. These results demonstrate that PUNF provides an
interpretable and robust framework for nonlinear filtering under
imperfect dynamics.
\end{abstract}
\end{summaryblock}

\section{Introduction}
\label{sec:introduction}
State estimation aims to infer the hidden state of a dynamical
system from noisy and incomplete observations~\cite{jazwinski1970stochastic}. In the Bayesian filtering
framework, the conditional state distribution evolves through a prediction step and
an update step, which incorporates the
new observation through Bayes' rule. This prediction-update recursion underlies
classical filters such as the Kalman filter (KF)~\cite{Kalman1961}, extended KF (EKF)~\cite{smith1962application}, unscented
KF (UKF)~\cite{julier2000new}, ensemble KF (EnKF)~\cite{evensen1994sequential}, and particle filter (PF)~\cite{gordon1993novel}. These methods have been
widely used in navigation~\cite{tian2024application}, target tracking~\cite{gao2019long}~\cite{liu2020deepmtt}, process control~\cite{khuntia2019efficient}. In the Deep Learning era, purely data-driven filters learn state estimation directly from the observations without physical models. Multilayer perceptrons~\cite{Mlpfilter}, RNN~\cite{parlos2001algorithmic,goel2024can}, transformers~\cite{goel2024can}, and variational latent-state models~\cite{krishnan2015deepkalmanfilters, campbell2021online} have been used to approximate filtering. These methods offer good expressive ability but require large amounts of labeled or simulated trajectories. However, real-world deployment is often subject
to imperfect regimes: the nominal drift dynamics may be inaccurate~\cite{course2023state},
the measurements may be noisy, sparse, or indirect~\cite{hermann1977nonlinear}, and reliable
ground-truth state trajectories may be scarce or unavailable.

Recent neural filtering methods have been developed to mitigate these limitations by learning part or all of the filtering procedure from data. Model-free and generative state-space models learn latent dynamics from observation sequences, including Deep Kalman Filters~\cite{krishnan2015deep}, Deep Variational Bayes Filters~\cite{karl2017deep}, and DANSE~\cite{ghosh2024danse}. Other methods preserve algorithmic filtering structures of certain parts. KalmanNet embeds a recurrent neural network into the KF flow to handle nonlinear dynamics with partial model knowledge, while its unsupervised variant avoids ground-truth state labels by
using internally predicted observations~\cite{revach2022kalmannet}. Differentiable particle filters~\cite{jonschkowski2018differentiable}, Backprop KF~\cite{haarnoja2016backprop}, and recurrent Kalman networks~\cite{becker2019recurrent} further combine deep networks with
recursive Bayesian filtering to handle complex observations or learned latent representations.

Despite these advances, existing neural state estimators still have two major
limitations in imperfect filtering regimes. \textbf{First}, many neural filters
lack a structurally interpretable filtering mechanism. Purely data-driven recurrent or variational estimators often learn a direct mapping from observation histories to state estimates, where the intermediate variables do not necessarily correspond to physically meaningful states~\cite{locatello2019challenging}.
As a result, the two fundamental units of Bayesian filtering, namely prediction and update, are often not explicitly represented as interpretable neural modules. This weakens the diagnostic value of the learned estimator and may limit its generalization when the dynamics, sensing conditions, or noise statistics deviate from those seen in training~\cite{ni2024adaptive}.
\textbf{Second}, many neural estimators rely heavily on direct state supervision or large amounts of paired state-observation data. Such supervision is often difficult to obtain in practice, since many internal states of physical and industrial systems are only indirectly sensed, or observable through a low-dimensional set of sensors~\cite{haber2018state}. A common remedy is to train on simulated trajectories, but these labels inherit the errors of the nominal model and may lead to a simulation-to-reality gap under imperfect dynamics~\cite{course2023state}. Therefore, a practical neural filter should be able to exploit the filtering structure and available observations as intrinsic supervision, while using reference states only when they are available.

Motivated by these observations, we propose a Prediction--Update Neural
Filtering (PUNF) framework for nonlinear state estimation under imperfect
dynamics. PUNF combines an interpretable Bayesian filtering structure
with flexible data-driven neural representations. The main contributions
of this paper are:
 \begin{itemize}
    \item By explicitly decomposing the neural state estimation into prediction and Bayesian update modules, PUNF naturally preserves the probabilistic structure of Bayesian filtering and clarifies the probabilistic roles of each network. This hybrid model- and data-driven architecture improves interpretability while supporting both self-supervised training and optional reference-based supervision.

    \item From a maximum a posteriori estimation perspective, we derive a Bayesian filtering-informed hybrid loss that combines a physical-consistency term derived from the Chapman--Kolmogorov equation with an observation-likelihood term and optional reference supervision. This design effectively integrates mechanistic knowledge with data-driven learning while reducing reliance on labeled state trajectories.
    \item For systems with inaccurate drift dynamics, we introduce a plug-in dynamic correction network $f_\xi$ to compensate for the nominal drift model $f_\Delta$. This enables joint dynamics correction and state estimation under limited reference data.
    \item Experiments on three representative nonlinear systems under both accurate and imperfect dynamics demonstrate that PUNF achieves superior
estimation accuracy and more stable performance than classical and learning-based filtering methods. Moreover, ablation and sensitivity studies further demonstrate the robustness of PUNF to limited reference data and moderate noise-covariance misspecification.
\end{itemize}

The rest of this paper is organized as follows.
Section~\ref{sec:2} introduces the state estimation problem and the Bayesian filtering framework. Section~\ref{sec:3} presents the proposed PUNF methodology. Section~\ref{sec:4} reports extensive numerical experiments on
representative nonlinear systems, together with ablation and sensitivity
analyses.
Section~\ref{sec:5} discusses the strengths, limitations, and future directions of the proposed framework. Finally, Section~\ref{sec:6} concludes the paper.

\section{Basic Conceptions and Preliminaries} \label{sec:2}

\subsection{Problem Formulation}
In this paper, we consider the following general form discrete state-observation system
\begin{equation} \label{eq:2.1}
\left \{
\begin{array}{lcl}
x_k  =  f(x_{k-1},t_k) + w_k, \\
y_k  = h(x_k,t_k) + v_k,
\end{array}
\right.
\end{equation}
Here, $x_k \in \mathbb{R}^n$ denotes the system states at time instant $k$, and $y_k \in \mathbb{R}^m$ denotes the corresponding observation. The vector-valued functions $f$ and $h$ characterize the state transition and observation models, respectively. The state noise process $\{w_k\}$ and observation noise $\{v_k\}$ are assumed to be mutually independent Gaussian white noise processes with covariance matrices $Q$ and $R$, respectively. The initial state \(x_0\) is independent of the process and observation
noise sequences.

\subsection{Bayesian Estimation}
The goal of state estimation is to give a posterior estimation $x^+_k$ of the states $x_k$ given all available observations $Y_k=\{y_0,\cdots,y_k\}$ up to the current time instant $k$ in a real-time manner. Assume that the conditional PDF of the states $x_k$ before and after the arrival of the latest observation $y_k$ is denoted by $p_k^{-} = p(x_k|Y_{k-1})$ (prior) and $p^{+}_k=p(x_k|Y_k)$ (posterior), respectively. In Bayesian state estimation theory, $p^{-}_k$ and $p^{+}_k$ are connected through the following laws:

\textbf{CK Predict:} during the time interval $[t_{k-1},t_k)$ of two consecutive observations, it is well known that the conditional PDF of the Markov state process $x_k$, i.e. $p(x_t|Y_{k-1})$ evolves according to the CK equation (corresponding to Fokker-Planck equation for continuous state process), for $\forall t \in [t_{k-1}, t_k),$
\begin{equation}\label{eq:2.2}
 p(x_t|Y_{k-1}) = \int_{x_{k-1}} p(x_t|x_{k-1}) p(x_{k-1}|Y_{k-1}) d{x_{k-1}},
\end{equation}
where $p(x_t|x_{k-1})$ is the state transition PDF.

\textbf{Bayesian Update:} when a new observation $y_k$ arrives, the posterior PDF $p^+_k$ is obtained by weighting the prior PDF $p_k^{-}$ with observation likelihood function $p(y_k|x_k)$,  i.e.
\begin{equation}\label{eq:2.3}
    p(x_k|Y_k) = \frac{p(y_k|x_k) p(x_k|Y_{k-1})}{p(y_k|Y_{k-1})}.
\end{equation}

\begin{figure}[!htbp]
\centering
\includegraphics[width=0.63\linewidth]{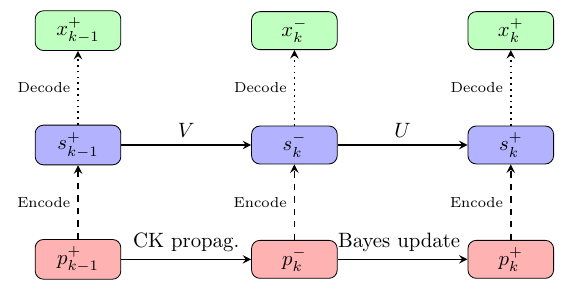}
\caption{Conditional probability-density $p^{+/-}_k$ evolution, encoded statistic representations $s^{+/-}_k$, and decoded state estimates $x^{+/-}_k$ between two consecutive observations.}
\label{fig1}
\end{figure}

These two laws characterize the predict--update structure of the general
filtering process. Figure~\ref{fig1} illustrates the probability and data
flow between two consecutive observations. The bottom row represents the
evolution of the conditional probability densities: the Chapman--Kolmogorov
equation propagates the posterior density $p^+_{k-1}$ to the prior density
$p^-_k$, while Bayes' rule transforms $p^-_k$ into the posterior density
$p^+_k$. The middle row contains the corresponding encoded statistic
representations $s^+_{k-1}$, $s^-_k$, and $s^+_k$, which are propagated
through the prediction map $V$ and the update map $U$, respectively. The
top row shows the decoded point estimates $x^+_{k-1}$, $x^-_k$, and
$x^+_k$, obtained from the associated statistic representations. Thus,
the figure distinguishes the probabilistic filtering laws from their
neural representation and state-estimation mappings.

\subsection{Assumptions}

In practice, the true state dynamics $f$, as well as the observation model $h$, may be difficult to model accurately due to the complexity of physical systems. In this work, we restrict our attention to the case in which the state dynamics $f$ is imperfectly represented by a mechanistic model $f_\Delta$, while the observation model $h$ is assumed to be known exactly.

\section{Methodology} \label{sec:3}
In this section, we develop a physics-informed state estimation framework for real-world applications based on recurrent neural network and the Bayes filtering laws mentioned above.

\subsection{Neural State Estimation Architecture}
\begin{figure}[!htbp]
\centering
\includegraphics[width=0.63\linewidth]{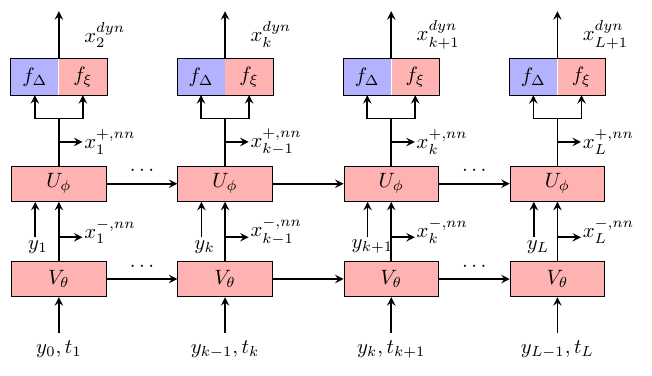}
\caption{PUNF architecture for system under imperfect dynamics.}
\label{fig2}
\end{figure}

The architecture of the proposed method is shown in Figure~\ref{fig2}. The model consists of three functional networks: the prior estimation network $V_{\theta}$, the posterior estimation network $U_{\phi}$, and the dynamic correction network $f_{\xi}$, each of which has a distinct and clear physical interpretation.

\subsubsection{Prior Estimation Network} The predict network \( V_{\theta}\) is designed to approximate the state prediction map \(V\), which contains a statistic encoder and a prior estimation generator. Its input is a sequence of $L$ time-observation pairs up to the last time step, i.e.,
\begin{equation}\label{seq-predict}
\mathcal{I}^{predict}_k:=\{(t_{j},y_{j-1})\}_{j=k-L+1}^{k}.
\end{equation}

Specifically, the input sequence is first propagated through a LSTM network $\textbf{Enc}^{predict}$ to encode the statistics of the conditional PDF $p^-_j$, which gives prior statistic hidden representation
\begin{equation} \label{eq:hminus}
    s^{-}_j  =  \textbf{Enc}^{predict}_{\theta}(s^{-}_{j-1},t_{j},y_{j-1}),
\end{equation}

Then the prior estimation  \(x^{-}_j\) is generated through a decoder network
\begin{equation} \label{eq:xminus}
    x^{-}_j  =  \textbf{Dec}_{\theta}(s^{-}_{j})=V_\theta(Y_{j-1},t_j),
\end{equation}

Since the current observation \(y_j\) is not used as input, the prediction network estimates the state prior to the measurement update.
\subsubsection{Posterior Estimation Network} The update network \(U_{\phi}\) is designed to approximate the Bayes update map \(U\) in Figure~\ref{fig1}. Its input is a sequence of the latest $L$ time-observation pairs, \begin{equation}
\mathcal{I}^{update}_k:=\{(t_{j},y_{j})\}_{j=k-L+1}^{k}.
\end{equation}

Based on the prior hidden statistic representations $s^-_j$ and the latest observation $y_j$, We use an LSTM network to encode the statistics of the conditional PDF $p^+_j$, which gives posterior statistic hidden representations
\begin{equation}
    s^{+}_j  =  \textbf{Enc}^{update}_{\phi}(s^{+}_{j-1},s^{-}_{j},t_j,y_j),
\end{equation}

Then the posterior point estimation  \(x^{+}_j\) is generated through a decoder network
\begin{equation}
    x^{+}_j = \textbf{Dec}_{\phi}^{update}(s^{+}_{j})=U_\phi(Y_j,t_j).
\end{equation}

\subsubsection{Dynamic Correction Network} To identify the unmodeled system dynamics, we represent the correction by a multi-layer perceptron (MLP) network $f_\xi$, where \(\xi\) denotes its parameters. Combined with the mechanistic model $f_\Delta$, we define the reconstructed dynamics approximation
\begin{equation}
\begin{aligned}
x^{dyn}_{j} := \tilde{f}(x^{+}_{j-1},t_j) =(f_\Delta+f_{\xi})(x^{+}_{j-1},t_j).
\end{aligned}
\end{equation}
where \(x^{dyn}_j\) is the forward-propagated state from the previous
posterior estimate, and \(\tilde{f}\) denotes the approximation of the
unknown true dynamics \(f\).

Since the state dynamics are corrected by the neural network \(f_{\xi}\), the state transition density is approximated by
\begin{equation}\label{eq:pdf-transition}
    p(x_j|x_{j-1}) \approx \mathcal{N}(x_j;\tilde{f}(x_{j-1},t_j),Q),
\end{equation}
here $\mathcal{N}$ denotes the Gaussian distribution.

\subsubsection{Architecture Motivation} The prediction-update architecture offers several advantages for neural filtering. By explicitly decomposing the estimator into a prediction network and an update network, it closely follows the fundamental
structure of Bayesian filtering. The prediction network estimates the
prior state using historical information and the system dynamics, while
the update network incorporates the current observation to obtain the
posterior estimate. This decomposition clearly separates the effects of
the system dynamics from those of the measurement information, thereby
improving the interpretability of the learned filter. Moreover, the
intermediate prior estimate provides a natural interface for imposing
Chapman--Kolmogorov consistency on the prediction step and Bayes' rule on
the update step. In the presence of imperfect dynamics,
the prediction module can further cooperate with a dynamic
correction network to compensate for model mismatch, while the update module continues to exploit the latest observations for state correction. Consequently, the proposed architecture combines the
structural interpretability of model-based filtering with the
adaptability of neural networks.

\subsection{Bayesian Filtering-Informed Loss}

In this subsection, we derive the training objective under the Bayesian filtering framework. The loss function consists of three components: an observation-likelihood
component, a Chapman--Kolmogorov consistency component consisting of an update and an prediction term, and an optional reference-supervision component. We first derive each of the three loss terms for time instant $t_j$, and then summarize the total objective.

\subsubsection{MAP-based Posterior Estimation Loss} Note the posterior-estimation network takes the latest $L$ time-observation pairs as input and outputs point estimations of the underlying states. Accordingly, we formulate the likelihood loss based on the joint probability density of the state and observation sequences over the corresponding observation window.

Let \(s=k-L+1\) denote the beginning of the observation window.
The network input consists of the latest \(L\) time-observation pairs,
\[
\{(t_j,y_j)\}_{j=s}^{k}.
\]
Conditioned on the observations before the current window, denoted by $Y_{s-1}$, and using the first-order Markov property of the state process and the conditional independence of the observations, the joint density of the state and observation sequences within the window
factorizes as
\begin{equation}
\label{eq:window-joint-density}
\begin{aligned}
&p(x_{s:k},y_{s:k}\mid Y_{s-1}) \\
&\quad =
p(x_s\mid Y_{s-1})
\prod_{j=s+1}^{k}p(x_j\mid x_{j-1})
\prod_{j=s}^{k}p(y_j\mid x_j).
\end{aligned}
\end{equation}

The MAP estimate of the state trajectory within the observation window
is defined as
\begin{equation}
\label{eq:window-map-trajectory}
\{x^{+}_j\}_{j=s}^{k}
=
\arg\max_{\{x_j\}_{j=s}^{k}}
p(x_{s:k}\mid y_{s:k},Y_{s-1}).
\end{equation}

By Bayes' rule,
\begin{equation}
\label{eq:window-bayes-rule}
p(x_{s:k}\mid y_{s:k},Y_{s-1})
=
\frac{
p(x_{s:k},y_{s:k}\mid Y_{s-1})
}{
p(y_{s:k}\mid Y_{s-1})
},
\end{equation}
where the evidence term
\(p(y_{s:k}\mid Y_{s-1})\) is independent of the state trajectory.
Therefore, the MAP estimation problem is equivalent to minimizing the
negative conditional log-joint density:
\begin{equation}
\label{eq:window-negative-log-joint}
\{x^{+}_j\}_{j=s}^{k}
=
\arg\min_{\{x_j\}_{j=s}^{k}}
\left[
-\log p(x_{s:k},y_{s:k}\mid Y_{s-1})
\right].
\end{equation}

Substituting the factorization in
\eqref{eq:window-joint-density}, the negative conditional log-joint density can be decomposed as
\begin{align}
&-\log p(x_{s:k},y_{s:k}\mid Y_{s-1})
\nonumber\\
& =
-\log p(x_s\mid Y_{s-1})
+
\sum_{j=s+1}^{k}
\left[-\log p(x_j\mid x_{j-1})\right]
\nonumber\\
& +
\sum_{j=s}^{k}
\left[-\log p(y_j\mid x_j)\right].
\label{eq:window-negative-log-decomposition}
\end{align}

Note the state transition and observation likelihood PDF are
\begin{equation}
\label{eq:window-gaussian-models}
\begin{aligned}
p(x_j\mid x_{j-1})
&=
\mathcal{N}\big(x_j;f(x_{j-1}),Q\big),
\qquad j=s+1,\ldots,k,\\
p(y_j\mid x_j)
&=
\mathcal{N}\big(y_j;h(x_j),R\big),
\qquad j=s,\ldots,k.
\end{aligned}
\end{equation}

For a Gaussian density
\(\mathcal{N}(z;\mu,\Sigma)\), its negative logarithm is
\begin{equation}
\label{eq:window-negative-log-gaussian}
-\log \mathcal{N}(z;\mu,\Sigma)
=
\frac{1}{2}
\|z-\mu\|_{\Sigma^{-1}}^2
+
\frac{1}{2}\log\det(2\pi\Sigma),
\end{equation}
where the Mahalanobis norm is defined as
\[
\|a\|_M^2 \triangleq a^{\top}Ma.
\]
Since \(Q\) and \(R\) are known and fixed, the corresponding
log-determinant terms are constant with respect to the state trajectory
and can be omitted from the MAP objective. Consequently,
\begin{align}
-\log p(y_j\mid x_j)
&=
\frac{1}{2}
\|y_j-h(x_j)\|_{R^{-1}}^2
+\mathrm{const},
\label{eq:window-observation-nll}
\\
-\log p(x_j\mid x_{j-1})
&=
\frac{1}{2}
\|x_j-f(x_{j-1},t_j)\|_{Q^{-1}}^2
+\mathrm{const}.
\label{eq:window-dynamics-nll}
\end{align}

If the boundary state prior is Gaussian,
\[
p(x_s\mid Y_{s-1})
=
\mathcal{N}(x_s;\mu_s,P_s),
\]
then
\[
-\log p(x_s\mid Y_{s-1})
=
\frac{1}{2}
\|x_s-\mu_s\|_{P_s^{-1}}^2
+\mathrm{const}.
\]

Therefore, after omitting all terms that are constant with respect to
the state trajectory and replacing the unknown true dynamics $f$ by its
learned approximation \(\tilde {f}\), the implementable MAP objective over
the observation window is
\begin{equation}
\label{eq:loss-update}
\begin{aligned}
\mathcal{L}_{update}(\{x^+_j\}_{j=s}^{k})
={}&
\underbrace{
\sum_{j=s}^{k}
\frac{1}{2}
\|y_j-h(x^+_j)\|_{R^{-1}}^2
}_{\mathcal{L}_{\mathrm{obs}}
\text{: observation likelihood term}}
\\
&+
\underbrace{
\sum_{j=s+1}^{k}
\frac{1}{2}
\|x^+_j-\tilde f(x^+_{j-1},t_j)\|_{Q^{-1}}^2
}_{\mathcal{L}_{\mathrm{ck-update}}
\text{: dynamics consistency term}}
\\
&+
\underbrace{
\frac{1}{2}
\|x^+_s-\mu_s\|_{P_s^{-1}}^2
}_{\mathcal{L}_{\mathrm{prior}}
\text{: boundary prior term}}.
\end{aligned}
\end{equation}

The first term encourages consistency between the estimated states and
the observations, whereas the second term penalizes deviations from the
prescribed system dynamics. The objective is evaluated at the state
estimates generated over the current observation window.

\begin{remark}[Boundary-state prior]
The boundary prior \(p(x_s\mid Y_{s-1})\) cannot be determined from the information available in the current observation window during model training. Although the corresponding boundary-prior term
\(\mathcal{L}_{\mathrm{prior}}\) is part of the formal MAP objective, it
is therefore omitted in the practical implementation. Accordingly, the
posterior loss used for training consists of the observation-likelihood
term and the within-window dynamical-consistency term, while
\(\mathcal{L}_{\mathrm{prior}}\) is excluded from the total objective.
\end{remark}

\subsubsection{Chapman--Kolmogorov Prediction Consistency Loss}
\label{sec:ck-loss}

The prediction network \(V_{\theta}\) takes a sequence of historical time-observation pairs (\ref{seq-predict}) as input and outputs a sequence of prior estimation $\{x^-_j\}_{j=s}^k$ which should satisfy the Chapman--Kolmogorov probability transition equation. Since the input at time \(j\) contains only the observation \(y_{j-1}\), the prediction network produces the prior estimate \(x_j^{-}\) before incorporating the current
observation \(y_j\).

According to the Chapman--Kolmogorov equation, the prior conditional density at time \(j\) is given by
\begin{equation}
\label{eq:ck-prior-density}
p(x_j\mid Y_{j-1})
=
\int
p(x_j\mid x_{j-1})
p(x_{j-1}\mid Y_{j-1})
\,\mathrm{d}x_{j-1}.
\end{equation}

The prior state estimate can be defined as the MAP estimate of the
prior density:
\begin{equation}
\label{eq:ck-map-estimate}
x_j^{-}=\arg\max_{x_j}p(x_j\mid Y_{j-1}).
\end{equation}

Equivalently, the prediction network can be trained by maximizing the prior log-likelihood evaluated at its output \(x_j^{-}\):
\begin{align}
&\max_{x_j^{-} }\log p(x_j^{-}\mid Y_{j-1})
\nonumber\\
&\quad = \max_{x_j^{-} }
\log
\mathbb{E}_{x_{j-1}\sim p_{j-1}^{+}}
\left[
p(x_j^{-}\mid x_{j-1})
\right].
\label{eq:ck-log-expectation1}
\end{align}
here we denote $p^+_j = p(x_{j}\mid Y_{j})$.

The posterior-estimation network introduced in the previous subsection provides MAP-based posterior state estimates
\(\{x_{j}^{+}\}_{j=s}^{k}\). We therefore adopt these estimates as a Dirac approximation to the posterior density \(p^+_{j}\). Accordingly, we have
\begin{equation}
\max_{x_j^{-}}\log p(x_j^{-}\mid Y_{j-1})\approx \max_{x_j^{-}}
\log p(x_j^{-}\mid x^+_{j-1})
\label{eq:ck-log-expectation2}
\end{equation}
The Dirac approximation is used only to obtain a tractable pointwise
surrogate for the CK integral; it does not imply that the true posterior
density is itself a Dirac distribution.

Using the Gaussian state-transition model (\ref{eq:pdf-transition}) and omitting the terms that are constant with respect to the network parameters, the negative log-likelihood
becomes
\begin{equation}
\label{eq:ck-single-step-loss}
\mathcal{L}_{\mathrm{ck-predict}} (x^-_j)
=\frac{1}{2}
\left\|
 x_j^{-}-\tilde{f}\left(
x_{j-1}^{+},t_j
\right)
\right\|_{Q^{-1}}^2.
\end{equation}

For the entire prior-estimation sequence
\(\{x_j^{-}\}_{j=s}^{k}\), the CK prediction consistency
loss is defined as
\begin{equation}
\label{eq:loss-ck}
\mathcal{L}_{\mathrm{ck-predict}} (\{x^-_j\}_{j=s}^k)
=
\frac{1}{2}
\sum_{j=s+1}^{k}
\left\|
x_j^{-}
-
\operatorname{sg}
\left(
 \tilde{f}\left(
x_{j-1}^{+},t_j
\right)
\right)
\right\|_{Q^{-1}}^2.
\end{equation}
Here, \(\operatorname{sg}(\cdot)\) denotes the stop-gradient operator, which treats the dynamic prediction as a fixed target during backpropagation and helps stabilize the optimization process. Since \(x_{s-1}^{+}\) is unavailable at the beginning of the window, the CK loss is evaluated over \(j=s+1,\ldots,k\).

This loss encourages the prior estimates generated from the time-observation sequence to remain consistent with the state-transition density implied by the Chapman--Kolmogorov equation.

\subsubsection{Reference Trajectory Supervision Loss}

When the system dynamics are imperfectly modeled and the state is only
partially observable, errors in recursive prior prediction may
accumulate and lead to biased posterior estimates. Therefore, when
available, a limited amount of reference state trajectory data is
introduced as optional supervision to anchor the posterior estimates
and improve the robustness of the filtering process. Let
\[
D^{\mathrm{ref}}
=
\left\{
\left(x_j^{\mathrm{ref}},y_j^{\mathrm{ref}}\right)
\right\}_{j=s}^{k}
\]
denote the reference data within the observation window.

We model the reference state as a noisy observation of the posterior
estimate generated by the neural network:
\begin{equation}
\label{eq:ref-density}
p\left(
x_j^{\mathrm{ref}}
\mid
x_j^{+}
\right)
=
\mathcal{N}
\left(
x_j^{\mathrm{ref}};
x_j^{+},
S_j
\right),
\end{equation}
where \(S_j\) denotes the covariance matrix of the reference-state
uncertainty.

The corresponding negative log-likelihood, after omitting terms that
are constant with respect to the network parameters, is
\begin{equation}
\label{eq:lref}
\mathcal{L}_{\mathrm{ref}}^{(j)}
=
\frac{1}{2}
\left\|
x_j^{+}
-
x_j^{\mathrm{ref}}
\right\|_{S_j^{-1}}^2.
\end{equation}

For the entire observation window, the reference supervision loss is
defined as
\begin{equation}
\label{eq:lref-window}
\mathcal{L}_{\mathrm{ref}}
=
\frac{1}{2}
\sum_{j=s}^{k}
\left\|
x_j^{+}
-
x_j^{\mathrm{ref}}
\right\|_{S_j^{-1}}^2.
\end{equation}

In practice, \(S_j\) can be assumed to be isotropic, i.e.,
\(S_j=\sigma_{\mathrm{ref}}^2 I\). In this case, its scalar factor can
be absorbed into the weight of the reference supervision loss, yielding
the standard squared-error objective.

\subsubsection{Total Objective Function}
For a batch of $M$ observation trajectories and reference
trajectories, the total loss uses exponentially weighted moving-average (EMA) weights
to balance the scales of the individual loss terms:
\begin{align}\label{eq:total-loss-new}
  & \mathcal{L}_{\mathrm{PUNF}}(\theta,\phi,\xi)= \frac{1}{M}
  \sum_{m=1}^{M}
  \left[ \lambda_1\mathcal{L}_{\mathrm{obs}} +\lambda_2\mathcal{L}_{\mathrm{ck-update}} +\lambda_3\mathcal{L}_{\mathrm{ck-predict}}
  +\lambda_4\mathcal{L}_{\mathrm{ref}} \right].
\end{align}
Here, for each loss term, the weight $\lambda_i$ is defined adaptively as
\begin{align}
    \operatorname{EMA}_t &= \beta \operatorname{EMA}_{t-1} + (1-\beta)\mathcal L_i, \\
    \lambda_i &= \frac{1}{(\operatorname{EMA}_t)^\alpha + \epsilon}
\end{align}
where we set $\beta = 0.9$ and $\alpha = 1$ for all experiments.

When reference trajectories are unavailable, the last term is omitted.

\section{Experiments} \label{sec:4}

\subsection{Settings}\label{sec:settings}
\subsubsection{Examples}
\label{sec:examples}
We validate the effectiveness of the proposed method on three representative highly nonlinear systems, including: 1) a one-dimensional (1D) highly oscillatory system, 2) the chaotic Lorenz--63 system, and 3) a ten-dimensional (10D) Lorenz--96 system. For each system, we consider two scenarios: an accurate dynamics scenario and an inaccurate dynamics scenario, in which the system dynamics are imperfectly modeled.

\paragraph{ \textbf{1D highly oscillatory system} } This system is a variant of the benchmark system~\cite{kitagawa1996monte} and is characterized by a multimodal state transition initially sampled $x_0 \sim \mathcal N(1,1)$ and a cubic observation function:
\begin{equation}
\label{eq:e1}
\begin{cases}
x_k =  ax_{k-1} + b\frac{x_{k-1}}{1+x_{k-1}^2} + 8\cos(1.2k) + w_k,\\
y_k =  \frac{1}{20}x_k^3+ v_k,
\end{cases}
\end{equation}
where $(a,b)$ are state dynamic coefficients, $w_k$ and $v_k$ are independent Gaussian white-noise with variance $\mathbb{E}[w_k^Tw_k] = Q=10.0$ and $\mathbb{E}[v_k^T v_k] = R=1.0$. The initial state $x_0$ is assumed to follow the Gaussian distribution $x_0\sim \mathcal{N}(1.0,1.0)$.

In the accurate scenario, the true state coefficients are set to $(a,b)=(0.5,25)$. In the inaccurate scenario, the true system uses these coefficients, while the mechanistic model $f_\Delta$ uses the mismatched values $(a,b)=(0.3,20)$.

\paragraph{\textbf{3D chaotic Lorenz--63 system}} We consider the chaotic Lorenz--63 system~\cite{lorenz1963} with a continuous-time state process and nonlinear discrete-time observations:
\begin{equation}
\label{eq:e2}
\left \{
\begin{aligned}
    dx_t & =
    \begin{pmatrix}
        {\sigma} (x_2 - x_1) \\
        x_1({\rho}-x_3) - x_2\\
        x_1x_2 - {\beta} x_3
    \end{pmatrix}dt + dw_t \\
    y_k & = \frac{1}{20}[x_1x_2^2,x_2^3,x_3^3]^T + v_k
\end{aligned}
\right.
\end{equation}
where the state process and observation noise variance satisfy $\mathbb{E}[dw_tdw_t^\top] = Qdt=10I_3dt$ and $\mathbb{E}[v_kv_k^\top]= R = I_3$, representing a scenario with significant stochastic volatility. The initial state $x_0$ is assumed to follow the Gaussian distribution $x_0\sim \mathcal{N}(\mu_0,P_0)$, where $\mu_0=(1.508870, -1.531271, 25.46091)^\top$, $P_0=10I_{3}$.

The true coefficients are $(\sigma,\rho,\beta)=(10,28,\frac{8}{3})$. In the inaccurate scenario, the true system
retains the above coefficients, whereas the mechanistic model
\(f_{\Delta}\) uses the mismatched coefficients
$ (\sigma,\rho,\beta)=(6,27,4). $

\paragraph{\textbf{10D Chaotic Lorenz--96 System}}
We further consider the ten-dimensional chaotic Lorenz--96 system with a continuous-time state process and nonlinear partial discrete-time observations:
\begin{equation}
\label{eq:I3}
\left\{
\begin{aligned}
dx_{i} &=
\left[
(x_{i+1}-x_{i-2})x_{i-1}-x_{i}+F\right] dt + dw_{i}, \\
y_k &= [x_{1}x_2^2,x_4x_5^2,x_7x_8^2]^\top + v_k.
\end{aligned}
\right.
\end{equation}
The state variables $x\in \mathbb{R}^{10}$ are subject to cyclic boundary conditions,
\[
x_{i+10}=x_{i}, \quad i\in\mathbb{Z},
\]
and the process and observation noises satisfy
\[
\mathbb{E}
\left[
dw_t dw_t^{\top}
\right]
=10I_{10}\,dt,
\quad
\mathbb{E}
\left[v_k v_k^{\top}\right]=R=I_3.
\]

The initial state $x_0$ is assumed to follow the Gaussian distribution $x_0\sim \mathcal{N}(\mu_0,P_0)$, where $\mu_0=(2.0, 4.0, 8.0, 6.0, 1.0, 5.0, 7.0, 3.0, 9.0, 0.0)^\top$, $P_0=10I_{10}$.

The system has ten-dimensional latent states but only three
nonlinear scalar observations, resulting in a partially observable
nonlinear filtering problem.

In the accurate-dynamics scenario, both the true system and the
mechanistic model use the same forcing parameter \(F=8\). In the
inaccurate-dynamics scenario, the true system retains \(F=8\), whereas
the mechanistic model \(f_{\Delta}\) uses the mismatched forcing
parameter \(F_{\Delta}=2\).

\subsubsection{Baselines} We benchmark our method (PUNF) against both classical state estimation algorithms and modern deep learning-based approaches. The classical baselines include EKF, IEKF and PF. Because EKF suffers significantly from nonlinear systems, we use the iterated version: IEKF~\cite{IEKF1993Bell} with 5 iterations. The initial values for these model-based approaches are set to $0.1$, $I_3$, $I_{10}$, respectively.

The deep learning baselines include RNN, LSTM, and KalmanNet. For each method, the results are computed over three independent runs, and both the mean value and the sample standard deviation are reported. For neural network-based baselines, the hyperparameters are kept identical to those of PUNF whenever applicable, except for architecture-specific settings.

\subsubsection{Implementation}
In all experiments, the prediction network $V_\theta$ and update network $U_\phi$ each employ one two-layer LSTM network, respectively. The system identification net $f_\xi$ employs an MLP network with three hidden layers. All experiments were conducted with Adam optimizer on a computer equipped with an NVIDIA GeForce RTX4090 GPU. Other detailed experimental configurations are provided in Table~\ref{tab:hyperparameters}.
\begin{table}[!htbp]
  \caption{Hyperparameter Settings for Different Systems. }
\label{tab:hyperparameters}
\centering
\renewcommand{\arraystretch}{1.00}
\footnotesize
\setlength{\tabcolsep}{3pt}
\begin{tabular}{ccccccccc}
\toprule
  \textrm{Example$_{\mathrm{scenario}}$}
  & \textrm{timestep}
  & \textrm{window\_size}
  & \textrm{epoch}
  & \begin{tabular}[c]{@{}c@{}}
      \textrm{\#training\_traj}\\ \textrm{traj\_time}
    \end{tabular}
  & \begin{tabular}[c]{@{}c@{}}
      \textrm{\#testing\_traj}\\
      \textrm{traj\_time}
    \end{tabular}
  & \textrm{batch\_size}
  & \textrm{hidden\_dim}
  & \begin{tabular}[c]{@{}c@{}}
      \textrm{\#particles}\\
      \textrm{in PF}
    \end{tabular}
    \\
  \midrule
  {\textbf{Example1}$_{\mathrm{accurate}}$}
  & 1.0
  & 10
  & 1000
  & \begin{tabular}[c]{@{}c@{}}10 \\100s\end{tabular}
  & \begin{tabular}[c]{@{}c@{}}100 \\300s\end{tabular}
  & 500
  & 64
  & 200
  \\
  \midrule
  {\textbf{Example1}$_{\mathrm{inaccurate}}$}
  & 1.0
  & 10
  & 1000
  & \begin{tabular}[c]{@{}c@{}}10 \\100s\end{tabular}
  & \begin{tabular}[c]{@{}c@{}}100 \\300s\end{tabular}
  & 500
  & 64
  & 200
  \\
  \midrule
  {\textbf{Lorenz63}$_{\mathrm{accurate}}$}
  & 0.01
  & 10
  & 1000
  & \begin{tabular}[c]{@{}c@{}}10 \\1s\end{tabular}
  & \begin{tabular}[c]{@{}c@{}}100 \\2s\end{tabular}
  & 500
  & 64
  & 200
  \\
  \midrule
  {\textbf{Lorenz63}$_{\mathrm{inaccurate}}$}
  & 0.01
  & 10
  & 2000
  & \begin{tabular}[c]{@{}c@{}}10 \\1s\end{tabular}
  & \begin{tabular}[c]{@{}c@{}}100 \\2s\end{tabular}
  & 500
  & 64
  & 200
  \\
  \midrule
  {\textbf{Lorenz96}$_{\mathrm{accurate}}$}
  & 0.01
  & 10
  & 1000
  & \begin{tabular}[c]{@{}c@{}}10 \\1s\end{tabular}
  & \begin{tabular}[c]{@{}c@{}}100 \\5s\end{tabular}
  & 500
  & 64
  & 200
  \\
  \midrule
  {\textbf{Lorenz96}$_{\mathrm{inaccurate}}$}
  & 0.01
  & 10
  & 2000
  & \begin{tabular}[c]{@{}c@{}}10 \\1s\end{tabular}
  & \begin{tabular}[c]{@{}c@{}}100 \\5s\end{tabular}
  & 500
  & 64
  & 200
  \\
  \bottomrule
\end{tabular}
\end{table}

\subsubsection{Evaluation Metric}
We evaluate the estimation accuracy and stability of different methods
using the mean root mean squared error (MRMSE) and its sample standard
deviation (STD). For learning-based methods, \(S_{\mathrm{train}}=3\) independent training
seeds are used, and each trained model is evaluated on the same \(N_{\mathrm{test}}=100\) test trajectories.

Specifically, the $d$-th state component RMSE at time step
\(k\) is computed across the \(N_{\mathrm{test}}\) test trajectories as
\begin{align}
    \mathrm{RMSE}(d,k)
    &=
    \sqrt{
    \frac{1}{N_{\mathrm{test}}}
    \sum_{m=1}^{N_{\mathrm{test}}}
    \left|
    x_{m,k}^{+}(d)
    -
    x_{m,k}^{\mathrm{ref}}(d)
    \right|^2
    },\notag
\end{align}
where $x_{m,k}^{+}(d)$ and $x_{m,k}^{ref}(d)$ denote the $d$-th estimated state and the true state at time step $k$ of the \(m\)-th test trajectory, respectively. The MRMSE is then computed by averaging the RMSE over all time steps and state dimensions:
\begin{equation}
\label{eq:mrmse-run}
\mathrm{MRMSE}
=
\frac{1}{nT}
\sum_{d=1}^{n}
\sum_{k=1}^{T}
\mathrm{RMSE}(d,k).
\end{equation}

For learning-based methods, the final reported MRMSE is the mean over \(S_{\mathrm{train}}\)
independent training seeds:
\begin{equation}
\label{eq:mrmse}
\mathrm{MRMSE}
=
\frac{1}{S_{\mathrm{train}}}
\sum_{i=1}^{S_{\mathrm{train}}}
\mathrm{MRMSE}^{(i)}.
\end{equation}

The corresponding sample standard deviation is defined as
\begin{equation}
\label{eq:std}
\mathrm{STD}
=
\sqrt{
\frac{1}{S_{\mathrm{train}}-1}
\sum_{i=1}^{S_{\mathrm{train}}}
\left(
\mathrm{MRMSE}^{(i)}
-
\mathrm{MRMSE}
\right)^2
}.
\end{equation}
A lower MRMSE indicates higher estimation accuracy, whereas a lower STD indicates more stable performance across independent runs.

The training time measures the wall-clock time (seconds) required to train a model from initialization until the completion of all prescribed training epochs. Let
\(T_{\mathrm{train}}^{(i)}\) denote the corresponding training time of the \(i\)-th independent training run. The
average training time (ATT) is defined as
\begin{equation}
\label{eq:att}
\mathrm{ATT}
=
\frac{1}{S_{\mathrm{train}}}
\sum_{i=1}^{S_{\mathrm{train}}}
T_{\mathrm{train}}^{(i)}.
\end{equation}

The inference time measures the average computational time  required to generate state estimates for one observation trajectory during the testing phase. The average inference time (AIT) is defined as
\begin{equation}
\label{eq:ait}
\mathrm{AIT}
=
\frac{1}{S_{\mathrm{train}}}
\sum_{i=1}^{S_{\mathrm{train}}}
\left (
\frac{1}{N_{\mathrm{test}}}
\sum_{m=1}^{N_{\mathrm{test}}}
    T_{\mathrm{infer}}^{(i,m)}
\right ),
\end{equation}
where \(T_{\mathrm{infer}}^{(i,m)}\) denotes the total inference time for
the \(m\)-th test trajectory in the $i$-th training run.

For classical filters, the reported MRMSE and standard deviation are computed over the same \(N_{\mathrm{test}}=100\) independent test trajectories. Since these methods do not involve model training, ATT is not applicable. Their AIT is computed by averaging the inference times over the \(N_{\mathrm{test}}\) test trajectories.

\subsubsection{Training Strategy}

To improve optimization stability under inaccurate scenarios, we adopt a three-stage training strategy.

\textbf{Stage-1:} In the first stage, only the dynamic correction network \(f_{\xi}\) is
optimized using the available reference trajectories
\(D^{\mathrm{ref}}\). Specifically, the corrected transition model is defined as
\begin{equation}
    \tilde{f}(x_k,t_k)
    =
    f_{\Delta}(x_k,t_k)+f_{\xi}(x_k,t_k).
\end{equation}

Given a consecutive reference state sequence
$x^{ref}_{s:k}=\{x^{ref}_{k-L+1},\ldots,x^{ref}_{k}\}$ in each training window, we minimize the one-step dynamics-identification loss over all consecutive state pairs:
\begin{equation}
    \mathcal{L}_{\mathrm{dyn}}(\xi)
    =\frac{1}{L}
    \sum_{j=s}^{k}
    \left\|
    \tilde{f}(x^{ref}_{j-1},t_{j})-x^{ref}_{j}
    \right\|_2^2.
\end{equation}

This stage pretrains \(f_{\xi}\) to compensate for the discrepancy between the imperfect mechanistic model \(f_{\Delta}\) and the underlying system dynamics \(f\) before training the neural filter.

\textbf{Stage-2:} In the second stage, the dynamic correction network \(f_{\xi}\) and the neural filtering networks $V_\theta,U_\phi$ are jointly optimized using the reference data \(D^{\mathrm{ref}}\). The training objective combines the dynamics-identification loss and the physics-informed loss
\begin{equation}
\label{eq:stage-two-loss}
\mathcal{L}_{\mathrm{stage\text{-}2}}
=\mathcal{L}_{\mathrm{dyn}}+\mathcal{L}_{\mathrm{PUNF}}
\end{equation}
This stage transfers the learned dynamics correction to the filtering network and encourages the state estimator and the corrected dynamics model to remain mutually consistent under limited reference supervision.

\textbf{Stage-3:} In the third stage, the learned correction network \(f_{\xi}\) is
frozen. We use the corrected dynamics \(\tilde{f}\) together with the observation model \(h\) to
generate synthetic state-observation trajectories. The filtering
networks \(V_{\theta}\) and \(U_{\phi}\) are then optimized using
\(\mathcal{L}_{\mathrm{PUNF}}\), while the parameters of \(f_{\xi}\)
remain fixed. Consequently, the final stage enlarges the effective
training set with physically corrected synthetic data while preventing
the learned dynamics correction from drifting away from the
reference-supported dynamics.

\subsection{Overall Performances}

\begin{table}[!htbp]
  \caption{Overall performance on Example 1. For learning-based methods,
  each training seed is evaluated using the same 100 inference seeds, and
  the reported results are averaged over the three training seeds. The
  classical filters are evaluated independently on the same 100 inference
  seeds.}
  \label{tab:overall_performance_example1}
  \centering
  \renewcommand{\arraystretch}{1.15}
  \small
  \setlength{\tabcolsep}{5pt}
  \begin{tabular}{lcccccc}
    \toprule
    Method
    & \multicolumn{3}{c}{Accurate}
    & \multicolumn{3}{c}{Inaccurate} \\
    \cmidrule(lr){2-4} \cmidrule(lr){5-7}
    & MRMSE$\downarrow$ & AIT(s)$\downarrow$ & ATT(s)$\downarrow$
    & MRMSE$\downarrow$ & AIT(s)$\downarrow$ & ATT(s)$\downarrow$ \\
    \midrule
    EKF       & 151.168$_{\pm21.198}$ & 0.006 & -- & 113.182$_{\pm12.751}$ & 0.006 & -- \\
    IEKF      & 29.554$_{\pm3.291}$ & 0.017 & -- & 18.991$_{\pm2.169}$ & 0.018 & -- \\
    PF        & \textbf{0.822$_{\pm0.036}$} & 0.437 & -- & 0.973$_{\pm0.039}$ & 0.439 & -- \\
    RNN       & 1.077$_{\pm0.017}$ & 0.048 & 12.836 & 1.077$_{\pm0.017}$ & 0.048 & 13.200 \\
    LSTM      & 1.206$_{\pm0.083}$ & 0.050 & 13.393 & 1.206$_{\pm0.083}$ & 0.050 & 14.754 \\
    KalmanNet & 7.005$_{\pm0.005}$ & 0.002 & 79.363 & 6.744$_{\pm0.002}$ & 0.002 & 85.074 \\
    PUNF w/o ref. & 0.953$_{\pm0.007}$ & 0.132 & 166.823 & -- & -- & --  \\
    PUNF       & 0.838$_{\pm0.008}$ & 0.132 & 176.910 & \textbf{0.857$_{\pm0.009}$} & 0.132 & 145.685 \\
    \bottomrule
  \end{tabular}
\end{table}

\begin{table}[!htbp]
  \caption{Overall performance on the 3D chaotic Lorenz--63 system. For
  learning-based methods, each training seed is evaluated using the same
  100 inference seeds, and the reported results are averaged over the three
  training seeds. The classical filters are evaluated independently on the
  same 100 inference seeds.}
  \label{tab:overall_performance_lorenz63}
  \centering
  \renewcommand{\arraystretch}{1.15}
  \small
  \setlength{\tabcolsep}{5pt}
  \begin{tabular}{lcccccc}
    \toprule
    Method
    & \multicolumn{3}{c}{Accurate}
    & \multicolumn{3}{c}{Inaccurate} \\
    \cmidrule(lr){2-4} \cmidrule(lr){5-7}
    & MRMSE$\downarrow$ & AIT(s)$\downarrow$ & ATT(s)$\downarrow$
    & MRMSE$\downarrow$ & AIT(s)$\downarrow$ & ATT(s)$\downarrow$ \\
    \midrule
    EKF       & 5.366$_{\pm0.547}$ & 0.004 & -- & 6.050$_{\pm1.068}$ & 0.004 & -- \\
    IEKF      & 2.129$_{\pm0.890}$ & 0.012 & -- & 2.395$_{\pm1.080}$ & 0.013 & -- \\
    PF        & 4.667$_{\pm2.251}$ & 0.255 & -- & 5.582$_{\pm2.647}$ & 0.254 & -- \\
    RNN       & 1.531$_{\pm0.983}$ & 0.034 & 11.857 & 1.312$_{\pm0.788}$ & 0.034 & 24.066 \\
    LSTM      & 1.878$_{\pm1.420}$ & 0.035 & 12.120 & 2.074$_{\pm1.911}$ & 0.035 & 24.804 \\
    KalmanNet & 3.730$_{\pm0.332}$ & 0.001 & 115.177 & 3.766$_{\pm0.395}$ & 0.001 & 226.213 \\
    PUNF w/o ref. & 1.162$_{\pm0.686}$ & 0.089 & 167.889 & -- & -- & --  \\
    PUNF       & \textbf{0.504$_{\pm0.006}$} & 0.089 & 163.642 & \textbf{0.915$_{\pm0.085}$} & 0.089 & 241.529 \\
    \bottomrule
  \end{tabular}
\end{table}

\begin{table}[!htbp]
  \caption{Overall performance on the 10D chaotic Lorenz--96 system. For
  learning-based methods, each training seed is evaluated using the same
  100 inference seeds, and the reported results are averaged over the three
  training seeds. The classical filters are evaluated independently on the
  same 100 inference seeds.}
  \label{tab:overall_performance_lorenz96}
  \centering
  \renewcommand{\arraystretch}{1.15}
  \small
  \setlength{\tabcolsep}{5pt}
  \begin{tabular}{lcccccc}
    \toprule
    Method
    & \multicolumn{3}{c}{Accurate}
    & \multicolumn{3}{c}{Inaccurate} \\
    \cmidrule(lr){2-4} \cmidrule(lr){5-7}
    & MRMSE$\downarrow$ & AIT(s)$\downarrow$ & ATT(s)$\downarrow$
    & MRMSE$\downarrow$ & AIT(s)$\downarrow$ & ATT(s)$\downarrow$ \\
    \midrule
    EKF       & 6.535$_{\pm0.782}$ & 0.018 & -- & 6.154$_{\pm0.686}$ & 0.019 & -- \\
    IEKF      & 6.326$_{\pm0.866}$ & 0.043 & -- & 6.258$_{\pm0.671}$ & 0.044 & -- \\
    PF        & 6.245$_{\pm0.493}$ & 1.464 & -- & 6.155$_{\pm0.530}$ & 1.489 & -- \\
    RNN       & 5.783$_{\pm0.248}$ & 0.083 & 12.668 & 5.914$_{\pm0.303}$ & 0.083 & 25.408 \\
    LSTM      & 6.145$_{\pm0.194}$ & 0.086 & 12.934 & 6.307$_{\pm0.241}$ & 0.086 & 25.063 \\
    KalmanNet & 6.367$_{\pm0.321}$ & 0.007 & 94.477 & 6.583$_{\pm0.277}$ & 0.007 & 183.785 \\
    PUNF w/o ref. & 4.760$_{\pm0.057}$ & 0.226 & 248.160 & -- & -- & --  \\
    PUNF      & \textbf{4.559$_{\pm0.045}$} & 0.224 & 245.495 & \textbf{4.761$_{\pm0.294}$} & 0.225 & 349.153 \\
    \bottomrule
  \end{tabular}
\end{table}

Tables~\ref{tab:overall_performance_example1},~\ref{tab:overall_performance_lorenz63}, and~\ref{tab:overall_performance_lorenz96} summarize the quantitative performance of PUNF and the competing methods, while representative state trajectories are shown in Figures~\ref{fig:ex1_visualization},~\ref{fig:l63_visualization}, and~\ref{fig:l96_visualization}.

\subsubsection{1D Highly Oscillatory System}
For the one-dimensional oscillatory system, PUNF achieves the best
performance among the learning-based baselines in both scenarios, with
MRMSEs of $0.838$ and $0.857$ under accurate and inaccurate dynamics,
respectively. Although the PF obtains a slightly lower mean error under
accurate dynamics, it exhibits larger variability across runs, and its
error increases from $0.822$ to $0.973$ when the dynamics become
inaccurate.

\subsubsection{3D Chaotic Lorenz--63 System}
For the Lorenz--63 system, PUNF achieves the lowest MRMSE in both
scenarios, with values of $0.504$ under accurate dynamics and $0.915$
under inaccurate dynamics. It also exhibits substantially smaller
variability across independent runs than the competing methods. These
results demonstrate that the
Bayesian filtering structure enables PUNF to exploit the available
mechanistic knowledge while mitigating the effects of model mismatch.

\subsubsection{10D Chaotic Lorenz--96 System}
For the Lorenz--96 system, PUNF achieves the best overall performance under
both accurate and inaccurate dynamics, with MRMSEs of $4.559$ and $4.761$,
respectively. It also exhibits substantially smaller variability across
independent runs, with standard deviations of $0.045$ and $0.294$,
compared with $0.866$ and $0.671$ for IEKF in the two scenarios,
respectively. These results demonstrate that PUNF provides accurate and
stable state estimates even in high-dimensional and partially observable
settings.

\subsubsection{Baseline Results} Across the experiments, EKF is sensitive to the strong
nonlinearity, whereas IEKF can be effective for some systems but is not
consistently robust to model mismatch. The PF performs well in the
one-dimensional example but becomes less competitive as the state
dimension increases. The learning-based baseline methods, including RNN, LSTM, and KalmanNet,
generally provide competitive estimates and often outperform the classical
filters, but their performance varies across systems and dynamics
scenarios. LSTM does not consistently improve upon the simpler RNN
baseline across the considered systems, while KalmanNet offers fast
inference but
tends to yield larger estimation errors than PUNF. Overall, these
baselines are less consistently accurate and stable than PUNF, especially
when the system is high-dimensional or the dynamics are imperfectly
modeled.

\subsubsection{PUNF Without Reference Supervision} The additional ``\textbf{PUNF w/o ref.}'' results in Tables~\ref{tab:overall_performance_example1}--\ref{tab:overall_performance_lorenz96} demonstrate that, under accurate scenarios, PUNF can achieve strong estimation performance without using reference trajectories. Although removing the reference-supervision loss increases the MRMSE from $0.838$ to $0.953$ for the one-dimensional system, from $0.504$ to $1.162$ for Lorenz--63, and from $4.559$ to $4.760$ for Lorenz--96, PUNF w/o ref. still outperforms the other learning-based baselines in all three examples. In the one-dimensional example, its error is slightly higher than that of the best-performing PF, but it remains better than the other competing methods. For Lorenz--63 and Lorenz--96, PUNF w/o ref. achieves the lowest MRMSE among the competing methods other than the full PUNF model. These results highlight that the mechanistic model and Bayesian filtering constraints can provide effective supervision even in the absence of reference trajectories, with reference supervision offering further performance gains when available.

\subsubsection{Trajectory Visualization and Computational Cost} 
\begin{figure}[!htbp]
  \centering
  \begin{subfigure}[t]{0.48\textwidth}
    \centering
    \includegraphics[
      width=\linewidth,
    ]{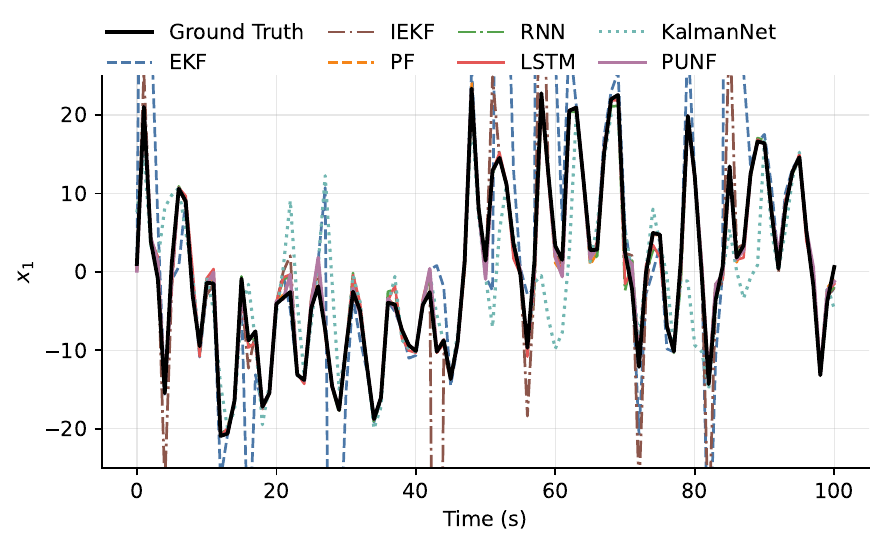}
    \caption{{\textbf{Accurate}}}
    \label{fig:example1_acc}
  \end{subfigure}
  \hfill
  \begin{subfigure}[t]{0.48\textwidth}
    \centering
    \includegraphics[
      width=\linewidth,
    ]{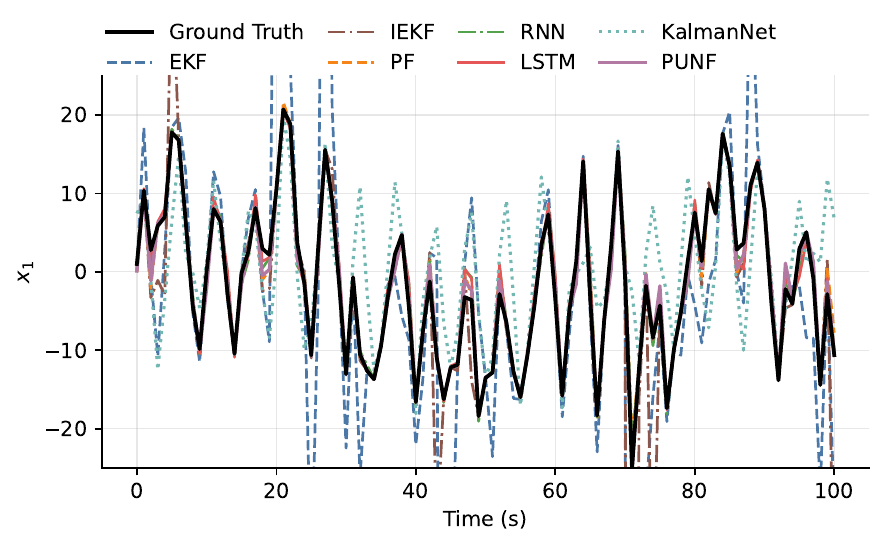}
    \caption{\textbf{Inaccurate}}
    \label{fig:example1_inacc}
  \end{subfigure}
  \caption{Trajectories under accurate and inaccurate dynamics for Example1 System.}
  \label{fig:ex1_visualization}
\end{figure}

\begin{figure}[!htbp]
  \centering
  \begin{subfigure}[t]{0.48\textwidth}
    \centering
    \includegraphics[
      width=\linewidth,
      keepaspectratio
    ]{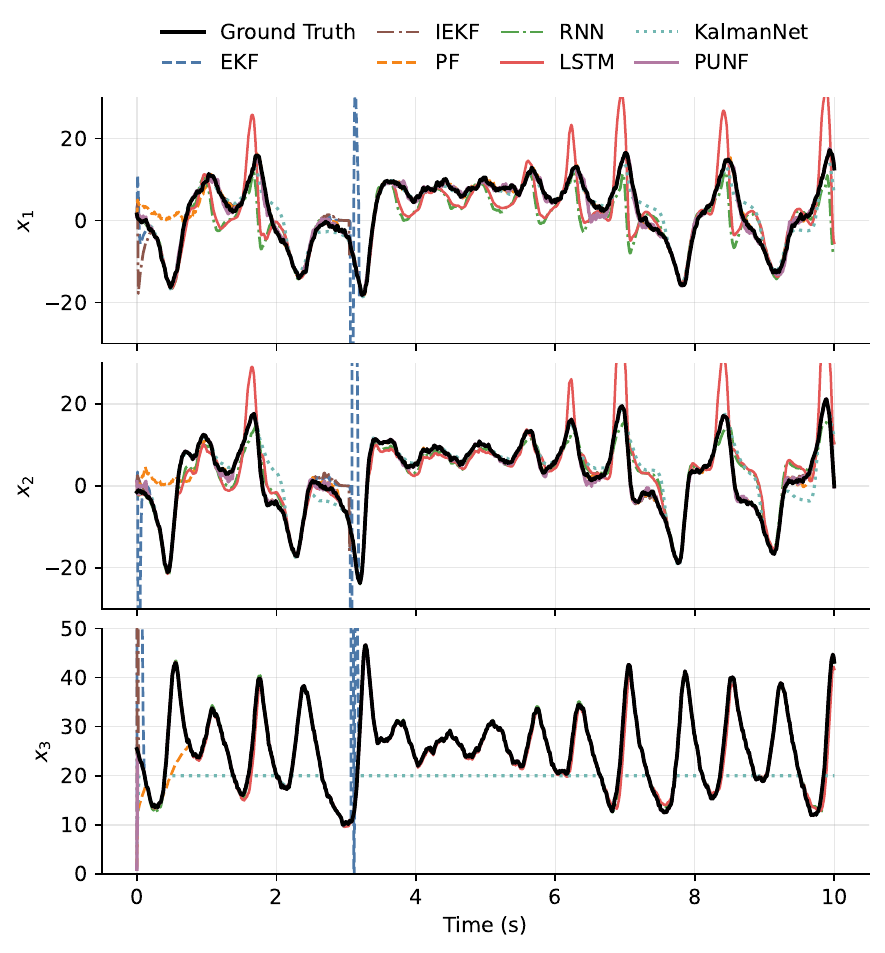}
    \caption{{\textbf{Accurate}}}
    \label{fig:lorenz63_acc}
  \end{subfigure}
  \hfill
  \begin{subfigure}[t]{0.48\textwidth}
    \centering
    \includegraphics[
      width=\linewidth,
      keepaspectratio
    ]{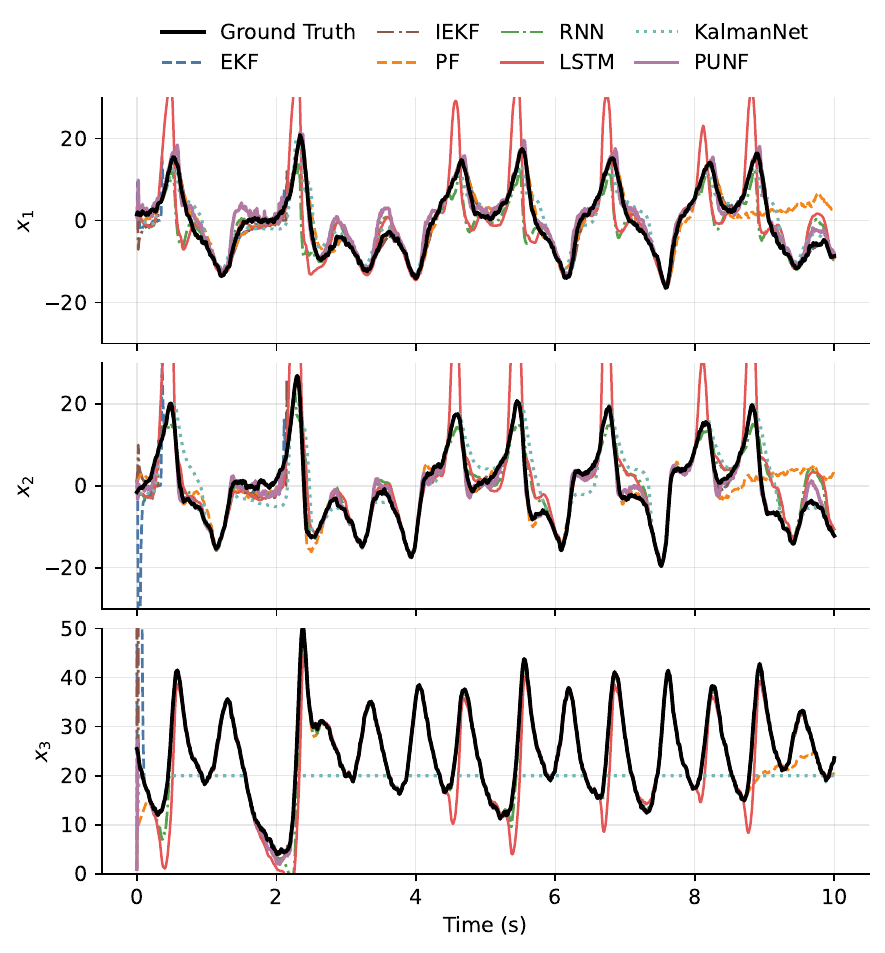}
    \caption{\textbf{Inaccurate}}
    \label{fig:lorenz63_inacc}
  \end{subfigure}

  \caption{Trajectories under accurate and inaccurate dynamics for Lorenz--63 systems.}
  \label{fig:l63_visualization}
\end{figure}

\begin{figure}[!htbp]
  \centering
  \begin{subfigure}[t]{0.48\textwidth}
    \centering
    \includegraphics[
      width=\linewidth,
      keepaspectratio
    ]{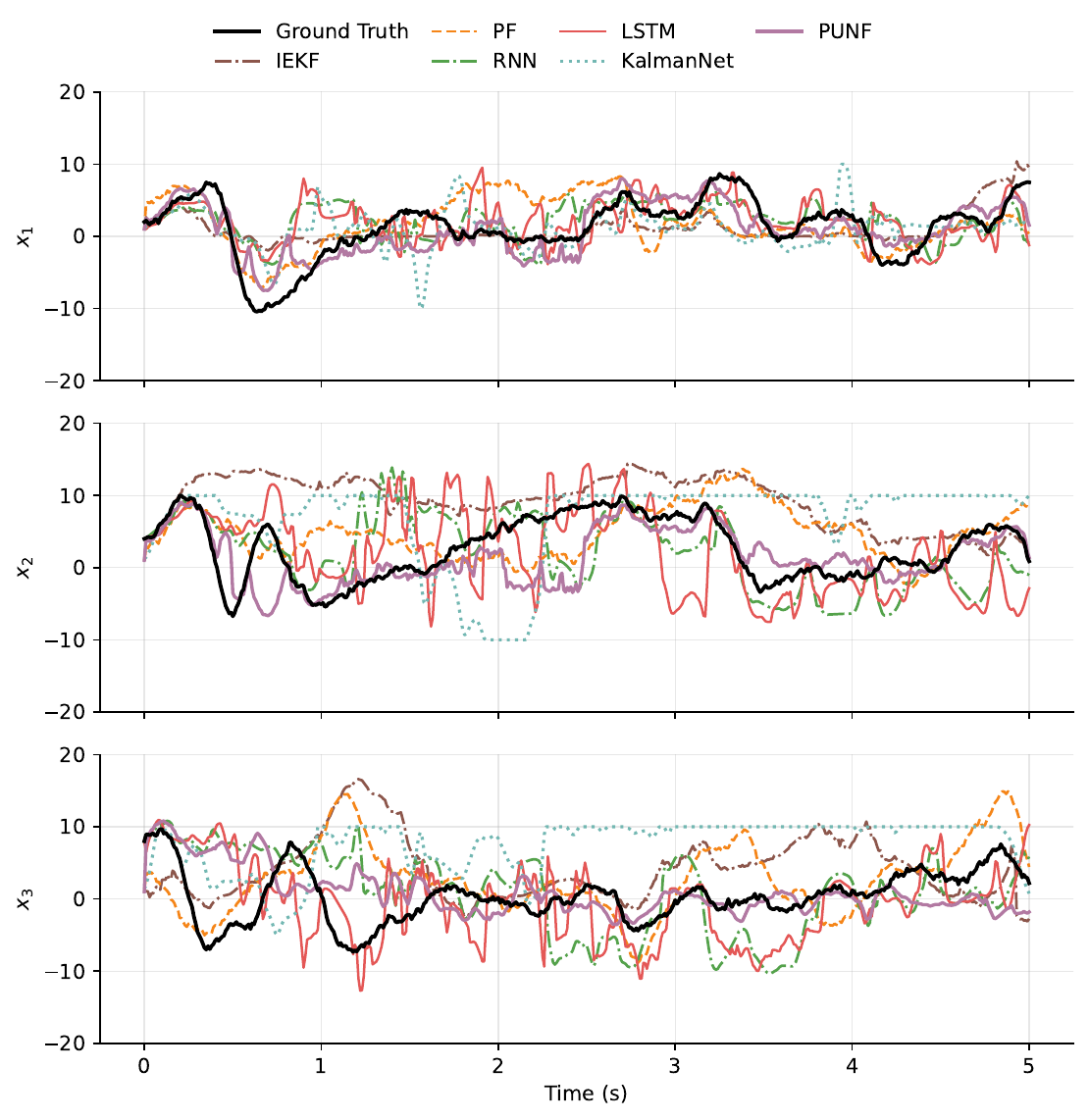}
    \caption{{\textbf{Accurate}}}
    \label{fig:lorenz96_acc}
  \end{subfigure}
  \hfill
  \begin{subfigure}[t]{0.48\textwidth}
    \centering
    \includegraphics[
      width=\linewidth,
      keepaspectratio
    ]{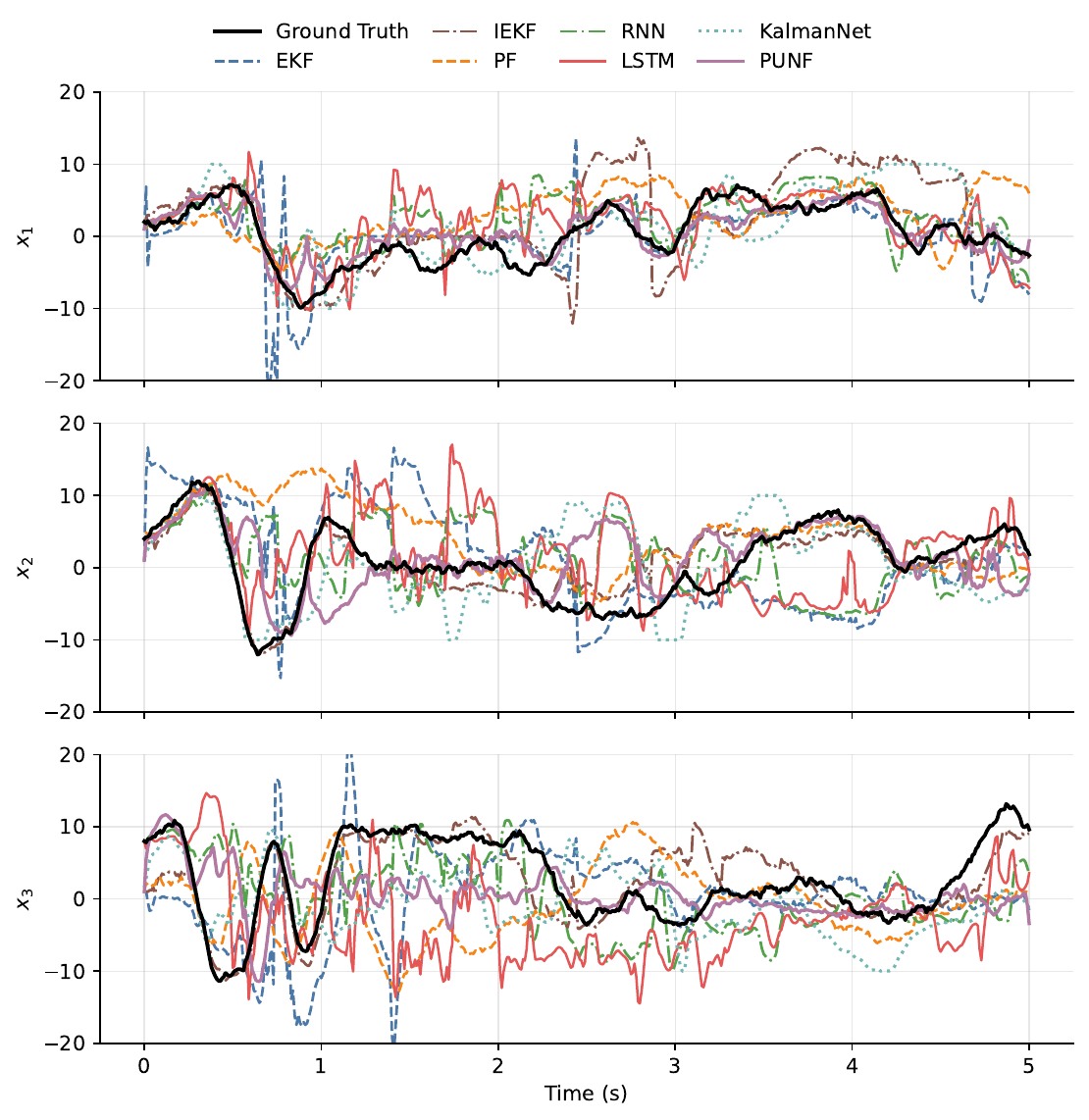}
    \caption{\textbf{Inaccurate}}
    \label{fig:lorenz96_inacc}
  \end{subfigure}

  \caption{Trajectories under accurate and inaccurate dynamics for Lorenz--96 systems.}
  \label{fig:l96_visualization}
\end{figure}

The trajectory plots in Figures~\ref{fig:ex1_visualization}--\ref{fig:l96_visualization}
are broadly consistent with these quantitative results: PUNF generally
tracks the ground-truth trajectories closely, including under inaccurate
dynamics, although its estimation error increases in the more challenging
high-dimensional Lorenz--96 case. PUNF requires more training and inference
time than the lightweight recurrent baselines, reflecting the additional
physical-consistency computations. This computational cost is accompanied
by more accurate and stable estimates than the neural baselines in most
settings.

\subsection{Ablation and Sensitivity Analysis}

In this section, we ablate each component of the loss function and perform
sensitivity analyses with respect to the number of reference trajectories
and the process- and observation-noise covariance matrices, $Q$ and $R$,
respectively. All experiments are conducted on the inaccurate Lorenz--63
benchmark, and the corresponding results are summarized in
Table~\ref{tab:loss_ablation_horizontal} (The arrows indicate that lower values are better.) and
Figure~\ref{fig:sensitivity_analysis}. Unless otherwise specified, all
hyperparameters are kept identical to those of the standard configuration
described in Section~\ref{sec:settings}.

\subsubsection{Ablation Studies}
\label{sec:ablation}
To explicitly isolate the contribution of each loss component, we evaluate
four loss configurations, including three ablated variants and the full
PUNF model, by selectively removing terms from the total objective. We
define
\[
\mathcal{L}_{\mathrm{ck}}
=
\mathcal{L}_{\mathrm{ck\text{-}update}}
+
\mathcal{L}_{\mathrm{ck\text{-}predict}}.
\]

\textbf{1) Data-driven only:}
Only the reference supervision loss
\(\mathcal{L}_{\mathrm{ref}}\) is retained. This variant serves as a
purely data-driven baseline and quantifies the contribution of the
observation-likelihood and physical-consistency terms.

\textbf{2) Without CK consistency:}
Both CK consistency terms,
\(\mathcal{L}_{\mathrm{ck\text{-}update}}\) and
\(\mathcal{L}_{\mathrm{ck\text{-}predict}}\), are removed. The remaining
objective consists of the observation-likelihood loss \(\mathcal{L}_{\mathrm{obs}}\) and the reference
supervision loss \(\mathcal{L}_{\mathrm{ref}}\). This variant evaluates the contribution of explicit
physical-consistency to the filtering performance.

\textbf{3) Without observation likelihood:}
The observation-likelihood loss \(\mathcal{L}_{\mathrm{obs}}\) is removed,
while the CK consistency and reference supervision losses are retained.
This variant examines whether the dynamic constraints and reference
information can provide reliable state estimates in the absence of the
observation-likelihood term.

\textbf{4) Full PUNF:}
All three components,
\(\mathcal{L}_{\mathrm{obs}}\), \(\mathcal{L}_{\mathrm{ck}}\), and
\(\mathcal{L}_{\mathrm{ref}}\), are retained. This configuration
corresponds to the complete proposed PUNF framework.

The corresponding results are shown in Table~\ref{tab:loss_ablation_horizontal}.
Across the independently trained configurations, reference supervision alone
yields an MRMSE of $0.990$ and a largest variability (std=$0.146$). The configuration with observation likelihood
and reference supervision achieves $0.867$, whereas the configuration with
CK consistency and reference supervision achieves the lowest MRMSE of
$0.821$. The full PUNF objective achieves an MRMSE of $0.915$ while jointly
incorporating observation, dynamical, and reference information. This
difference indicates that the loss components interact non-additively and
that the best configuration can depend on the particular training setting.
\begin{itemize}
\item Reference supervision alone performs worst, whereas adding either the observation-likelihood or CK consistency term improves the estimation accuracy.
\item The CK-based variant achieves the lowest mean MRMSE in this ablation study. Although the full objective is not the best under this particular setting, it provides the most complete probabilistic formulation by combining all three loss components and remains competitive with the ablated configurations.
\end{itemize}

\begin{table}[!htbp]
  \caption{Ablation and sensitivity results on the inaccurate Lorenz--63
  system. Each value is reported as the mean $\pm$ sample standard
  deviation over the available runs.}
  \label{tab:loss_ablation_horizontal}
  \centering
  \small
  \begin{tabular}{lccccc}
    \toprule
    Group & Configuration & Runs & MRMSE $\downarrow$ & AIT(s) $\downarrow$  & ATT(s) $\downarrow$ \\
    \midrule
    Loss & Only $\mathcal{L}_{\mathrm{ref}}$ & 3 & 0.990$_{\pm0.146}$ & 0.087 $\pm$ 0.000 & 233.720 $\pm$ 2.612 \\
    Loss & $\mathcal{L}_{\mathrm{obs}}+\mathcal{L}_{\mathrm{ref}}$ & 3 & 0.867$_{\pm0.057}$ & 0.087 $\pm$ 0.000 & 240.348 $\pm$ 0.502 \\
    Loss & $\mathcal{L}_{\mathrm{ck}}+\mathcal{L}_{\mathrm{ref}}$ & 3 & \textbf{0.821$_{\pm0.032}$} & 0.087 $\pm$ 0.000 & 236.688 $\pm$ 1.608 \\
    Loss & Full $\mathcal{L}_{\mathrm{PUNF}}$ & 3 & 0.915$_{\pm0.085}$ & 0.087 $\pm$ 0.000 & 240.295 $\pm$ 0.133 \\
    \midrule
    Ref. tracks & 5 & 3 & 0.917$_{\pm0.073}$ & 0.089 $\pm$ 0.000 & 232.622 $\pm$ 4.749 \\
    Ref. tracks & 10 & 3 & 0.915$_{\pm0.085}$ & 0.089 $\pm$ 0.000 & 241.722 $\pm$ 1.879 \\
    Ref. tracks & 20 & 3 & 0.870$_{\pm0.139}$ & 0.089 $\pm$ 0.000 & 246.032 $\pm$ 3.049 \\
    Ref. tracks & 30 & 3 & 0.893$_{\pm0.149}$ & 0.089 $\pm$ 0.000 & 256.628 $\pm$ 2.159 \\
    Ref. tracks & 40 & 3 & \textbf{0.832$_{\pm0.081}$} & 0.089 $\pm$ 0.000 & 257.867 $\pm$ 1.622 \\
    \midrule
    $Q$ factor & 1 & 3 & 0.915$_{\pm0.085}$ & 0.086 $\pm$ 0.001 & 236.095 $\pm$ 3.116 \\
    $Q$ factor & 2 & 3 & 0.863$_{\pm0.060}$ & 0.087 $\pm$ 0.001 & 236.828 $\pm$ 0.978 \\
    $Q$ factor & 3 & 3 & 0.858$_{\pm0.013}$ & 0.088 $\pm$ 0.001 & 238.395 $\pm$ 0.535 \\
    $Q$ factor & 4 & 3 & \textbf{0.834$_{\pm0.054}$} & 0.089 $\pm$ 0.001 & 237.674 $\pm$ 1.576 \\
    $Q$ factor & 5 & 3 & 0.871$_{\pm0.031}$ & 0.086 $\pm$ 0.000 & 239.084 $\pm$ 1.447 \\
    \midrule
    $R$ factor & 1 & 3 & \textbf{0.915$_{\pm0.085}$} & 0.089 $\pm$ 0.000 & 236.487 $\pm$ 1.063 \\
    $R$ factor & 2 & 3 & 0.944$_{\pm0.081}$ & 0.089 $\pm$ 0.001 & 237.546 $\pm$ 1.384 \\
    $R$ factor & 3 & 3 & 0.978$_{\pm0.100}$ & 0.090 $\pm$ 0.001 & 236.542 $\pm$ 1.109 \\
    $R$ factor & 4 & 3 & 1.022$_{\pm0.142}$ & 0.088 $\pm$ 0.001 & 235.644 $\pm$ 0.964 \\
    $R$ factor & 5 & 3 & 1.030$_{\pm0.147}$ & 0.087 $\pm$ 0.001 & 222.284 $\pm$ 0.507 \\
    \bottomrule
  \end{tabular}

\end{table}

\subsubsection{Sensitivity Analysis}
\begin{figure}[!htbp]
  \centering
  \begin{subfigure}[t]{0.438\textwidth}
    \centering
    \includegraphics[width=\linewidth]{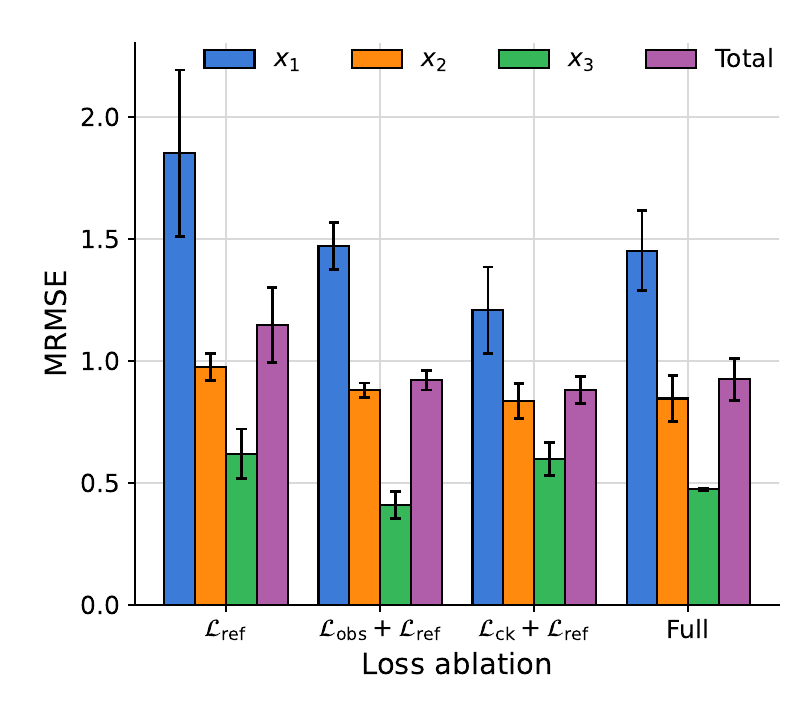}
    \caption{Loss component ablation.}
    \label{fig:sensitivity_ablation}
  \end{subfigure}
  \hspace{0.025\textwidth}
  \begin{subfigure}[t]{0.438\textwidth}
    \centering
    \includegraphics[width=\linewidth]{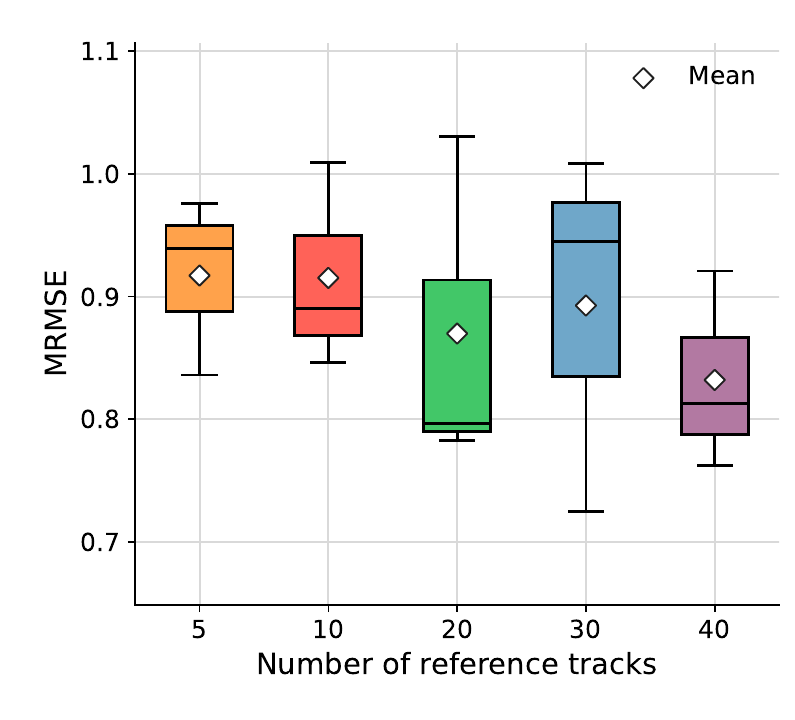}
    \caption{Effect of reference tracks.}
    \label{fig:sensitivity_ref_tracks}
  \end{subfigure}

  \vspace{1mm}

  \begin{subfigure}[t]{0.438\textwidth}
    \centering
    \includegraphics[width=\linewidth]{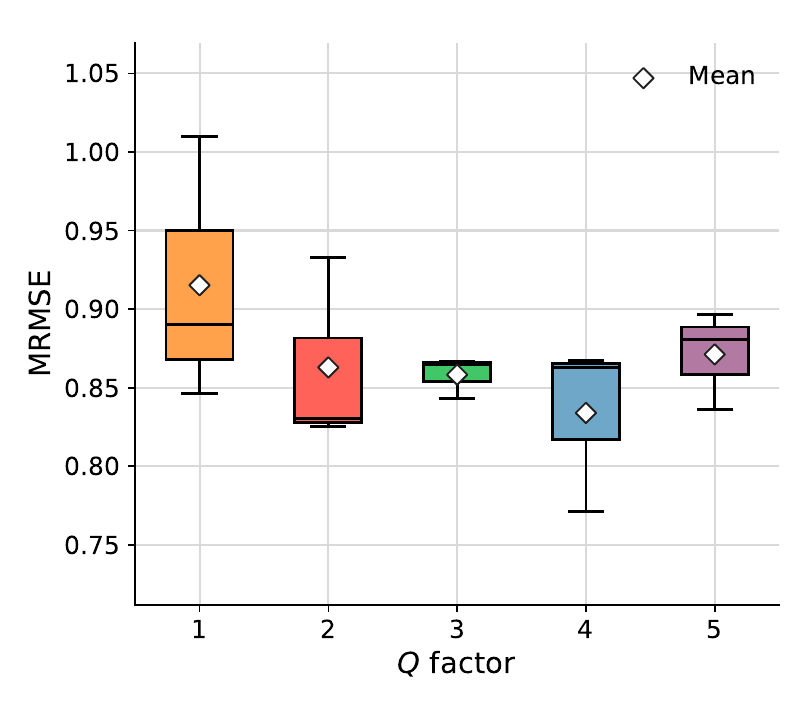}
    \caption{Effect of $Q$ noise factor.}
    \label{fig:sensitivity_q_factor}
  \end{subfigure}
  \hspace{0.025\textwidth}
  \begin{subfigure}[t]{0.438\textwidth}
    \centering
    \includegraphics[width=\linewidth]{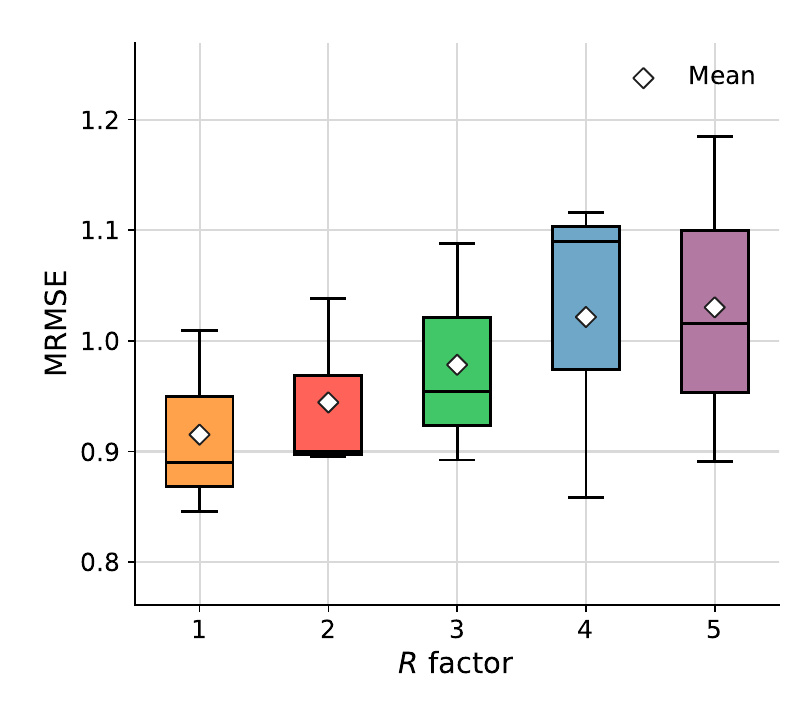}
    \caption{Effect of $R$ noise factor.}
    \label{fig:sensitivity_r_factor}
  \end{subfigure}

  \caption{Ablation and Sensitivity Analysis.}
  \label{fig:sensitivity_analysis}

\end{figure}

To further assess the robustness of PUNF under inaccurate dynamics, we
vary the number of reference trajectories and the assumed process and
observation noise covariances. The results are shown in
Figures~\ref{fig:sensitivity_ref_tracks},~\ref{fig:sensitivity_q_factor},
and~\ref{fig:sensitivity_r_factor}. The reference-track sweep yields
MRMSEs of $0.917$, $0.915$, $0.870$, $0.893$, and $0.832$ for
5, 10, 20, 30, and 40 reference trajectories, respectively. Thus,
PUNF remains effective with only a small amount of reference supervision,
while increasing the number of reference tracks generally improves the
estimate relative to the five-track setting. The trend is not strictly
monotonic, since the performance depends on both the amount and the specific
content of the reference data.

The $Q$-factor sweep gives MRMSEs between $0.834$ and $0.915$ for factors
from $1$ to $5$, with the lowest value at $4Q$. The nonmonotonic trend,
including a slight increase at $5Q$, suggests that moderate relaxation of
the process-model constraint can be beneficial under imperfect dynamics,
but excessive relaxation may reduce the benefit of the mechanistic model.
The $R$-factor sweep performs best at the nominal setting $R$ ($0.915$)
and degrades gradually as the observation-noise covariance is increasingly
overestimated, reaching $1.030$ at $5R$. These results indicate that PUNF
is moderately robust to process- and observation-noise covariance
misspecification, although its performance is not invariant to arbitrary
changes in the assumed noise statistics.

\FloatBarrier
\section{Discussion}
\label{sec:5}

\subsection{Interpretation and Strengths}

The proposed PUNF framework can be interpreted as a neural approximation
of the prediction--update structure of Bayesian filtering. The prediction
network estimates the prior state before the current observation is
incorporated, whereas the update network produces the posterior estimate
by exploiting the current observation. This decomposition assigns distinct
probabilistic roles to the two recurrent networks and improves the
interpretability of the filtering process.

The corresponding loss terms have complementary functions. The
Chapman--Kolmogorov consistency loss constrains the prior prediction to
remain compatible with the prescribed state-transition model. The
observation-likelihood loss constrains the posterior update using the
current measurement, while the optional reference supervision loss
provides additional guidance when the mechanistic dynamics are imperfect.
Therefore, the proposed objective combines physical consistency,
observation information, and data supervision within a unified framework.

A key strength of PUNF is its flexibility under different levels of model
knowledge. When the mechanistic dynamics are accurate, the framework can
be trained primarily from simulated state--observation trajectories
without requiring extensive ground-truth state labels. When the dynamics
are imperfect, the dynamics-correction network and the limited reference
trajectories provide a mechanism for adapting the physical model while
preserving the prediction--update structure. In addition, the modular
architecture allows the prediction network, update network, and individual
loss components to be analyzed or modified independently.

\subsection{Limitations and Future Work}

The proposed framework represents both the prior and posterior densities
by their MAP point estimates. This approximation is reasonable when the
corresponding densities are unimodal and sufficiently concentrated around
their modes. More specifically, if the negative log-density is locally
well approximated by a quadratic function around the MAP point, the density
admits a local Gaussian approximation:
\[
p(x)
\approx
\mathcal{N}
\left(
x^{\mathrm{MAP}},
H^{-1}
\right),
\]
where
\[
H
=
-\nabla^2 \log p(x)
\big|_{x=x^{\mathrm{MAP}}}.
\]
When \(H\) is positive definite with sufficiently large eigenvalues, the
density is sharply concentrated, and the MAP point provides a
representative estimate of the underlying state distribution.

However, this approximation may be inaccurate for broad, highly skewed,
or multimodal densities, since a single point cannot represent estimation
uncertainty or multiple posterior modes. Consequently, a limitation of
the current framework is that it produces point estimates without an
explicit measure of estimation confidence.

In future work, the decoders could be extended to output distributional
parameters, such as the mean and covariance of the prior and posterior
state distributions. Alternatively, particles or other expressive
distributional representations could be used to preserve multimodality.
These extensions would enable PUNF to provide uncertainty-aware and
confidence-calibrated state estimates.

A further limitation is that the current formulation assumes that the
observation model is known exactly and focuses only on state-dynamics
mismatch. This assumption may be restrictive in practical applications,
where both the dynamics and the observation model can be imperfect. A
natural direction for future work is therefore to jointly learn or correct
the state-transition and observation models while accounting for their
respective uncertainties.

\section{Conclusion}
\label{sec:6}

In this paper, we proposed PUNF, an interpretable prediction--update neural
filter for nonlinear state estimation under imperfect dynamics. By assigning
distinct probabilistic roles to the prediction and update networks and
deriving a hybrid loss from Bayesian filtering laws, PUNF combines
mechanistic knowledge with data-driven learning while allowing reference
supervision to remain optional.

Experiments on three representative nonlinear systems show that PUNF
generally achieves competitive or superior estimation accuracy with stable
performance across independent runs. PUNF also maintains strong performance
with accurate dynamics and limited reference data, while its dynamics-
correction mechanism improves robustness under model mismatch. Ablation and
sensitivity studies further support the effectiveness of the proposed loss
components and the robustness of PUNF to moderate changes in data
availability and noise statistics.

Future work will extend PUNF to jointly handle observation-model mismatch
and estimation uncertainty.

\section*{Acknowledgment}
The authors used AI-assisted language tool to improve the English presentation of this manuscript
\cite{openai2026chatgpt}. All AI-generated content was critically reviewed, verified, and substantially revised by the authors. The authors remain fully responsible for the
content, analysis, and conclusions of this work.

\begingroup
\small
\newcommand{\BIBdecl}{\setlength{\itemsep}{3pt}\setlength{\parsep}{0pt}}
\bibliographystyle{IEEEtran}
\bibliography{ref}
\endgroup
\end{document}